\RequirePackage[T1]{fontenc}
\documentclass[conference]{IEEEtran}
\IEEEoverridecommandlockouts
\usepackage{times}
\usepackage[numbers,sort&compress]{natbib}

\usepackage{amsmath,amssymb,amsfonts}
\usepackage{graphicx}
\usepackage{textcomp}
\usepackage[dvipsnames,table]{xcolor}
\usepackage{booktabs}
\usepackage{xspace}
\let\labelindent\relax
\usepackage{enumitem}
\usepackage{capt-of}
\graphicspath{{figures/}}

\usepackage{tikz}

\tikzset{task pictogram/.style={
  x=1ex,y=1ex,baseline=1.17ex,
  line width=0.37pt,line cap=round,
  line join=round,draw=black!88
}}

\newcommand{\taskicon}[1]{\mbox{#1}}

\newcommand{\iconbarbell}{\tikz[task pictogram]{\path[use as bounding box] (-3.5,0) rectangle (3.5,3.4);
  \draw[line width=0.65pt,black!80] (-3.35,1.7)--(3.35,1.7);
  \foreach \s in {-1,1}{\begin{scope}[xscale=\s]
      \draw[fill=black!65,rounded corners=0.24pt]
        (2.55,0.65) rectangle (2.96,2.75);
      \draw[fill=black!82,rounded corners=0.30pt]
        (1.91,0.35) rectangle (2.53,3.05);
      \draw[fill=black!22,rounded corners=0.12pt]
        (1.60,1.28) rectangle (1.90,2.12);
      \draw[white,opacity=0.65,line width=0.24pt]
        (2.13,0.60)--(2.13,2.80);
    \end{scope}}}}

\newcommand{\iconladder}{\tikz[task pictogram]{\path[use as bounding box] (0,0) rectangle (3.8,3.4);
  \draw[black!68,line width=0.48pt]
    (1.65,3.13)--(3.28,0.20)
    (2.23,3.13)--(3.65,0.20);
  \draw[black!68] (1.03,1.33)--(2.92,1.33);
  \foreach \y/\xl/\xr in {
    0.66/0.54/1.91,
    1.33/0.78/2.02,
    2.00/1.02/2.13,
    2.67/1.26/2.24}{\draw[black!85,line width=0.50pt] (\xl,\y)--(\xr,\y);}
  \draw[line width=0.72pt]
    (0.36,0.18)--(1.45,3.17)--(2.33,3.17)--(1.82,0.18);
  \draw[line width=0.57pt]
    (0.20,0.18)--(0.51,0.18)
    (1.65,0.18)--(1.98,0.18)
    (3.15,0.18)--(3.40,0.18)
    (3.53,0.18)--(3.78,0.18);}}

\newcommand{\icondolly}{\tikz[task pictogram]{\path[use as bounding box] (0,0) rectangle (4.3,3.4);
  \draw[black!65,fill=black!55] (1.03,0.43) circle (0.33);
  \draw[line width=0.62pt,rounded corners=0.65pt]
    (0.62,0.65)--(0.62,2.92)--(0.88,3.17)
    --(1.72,3.17)--(1.94,2.95)--(1.94,0.75);
  \draw[line width=0.39pt] (0.62,2.29)--(1.94,2.29);
  \draw[fill=black!25]
    (0.62,0.54)--(2.96,0.54)
    --(3.93,0.97)--(1.63,0.97)--cycle;
  \draw[fill=black!15]
    (1.16,0.76) rectangle (2.95,1.73);
  \draw[fill=black!30]
    (2.95,0.76)--(3.78,1.08)
    --(3.78,2.05)--(2.95,1.73)--cycle;
  \draw[fill=black!6]
    (1.16,1.73)--(1.99,2.05)
    --(3.78,2.05)--(2.95,1.73)--cycle;
  \draw[fill=black!82] (0.66,0.45) circle (0.39);
  \fill[black!15] (0.66,0.45) circle (0.13);}}

\newcommand{\iconpallet}{\tikz[task pictogram]{\path[use as bounding box] (0,0) rectangle (6.3,3.4);
  \draw[line width=0.66pt,rounded corners=0.85pt]
    (0.93,2.50)--(0.48,2.88)--(0.53,3.15)
    --(1.13,3.15)--(1.43,2.88)--cycle;
  \draw[line width=0.72pt] (0.93,2.50)--(1.74,0.83);
  \draw[fill=black!55,rounded corners=0.20pt]
    (1.22,0.48)--(1.47,1.12)
    --(2.10,1.12)--(2.51,0.48)--cycle;
  \draw[fill=black!28]
    (1.83,0.47)--(5.69,0.47)
    --(6.12,0.71)--(2.25,0.71)--cycle;
  \draw[fill=black!68] (1.68,0.39) circle (0.33);
  \draw[fill=black!68] (5.51,0.35) circle (0.23);
  \fill[black!16] (1.68,0.39) circle (0.10);
  \draw[fill=black!20]
    (2.36,0.72) rectangle (5.30,0.99);
  \draw[fill=black!15]
    (2.52,0.99) rectangle (5.10,2.28);
  \draw[fill=black!30]
    (5.10,0.99)--(5.89,1.31)
    --(5.89,2.60)--(5.10,2.28)--cycle;
  \draw[fill=black!6]
    (2.52,2.28)--(3.31,2.60)
    --(5.89,2.60)--(5.10,2.28)--cycle;
  \draw[black!78,line width=0.34pt]
    (3.27,0.72)--(3.27,0.99)
    (4.36,0.72)--(4.36,0.99);}}

\definecolor{trialcool}{HTML}{257DE0}

\usepackage{dblfloatfix}
\ifdefined\pdfsuppressptexinfo\pdfsuppressptexinfo=-1\fi

\usepackage[bookmarks=true,hidelinks]{hyperref}
\usepackage[capitalise,nameinlink,noabbrev]{cleveref}
\crefname{figure}{Fig.}{Figs.}
\Crefname{figure}{Fig.}{Figs.}
\crefname{equation}{Eq.}{Eqs.}
\Crefname{equation}{Eq.}{Eqs.}
\crefname{table}{Table}{Tables}
\Crefname{table}{Table}{Tables}

\newcommand{\coolname}{\texttt{MuscleMan}\xspace}

\begin{document}

\title{MuscleMan: Safe Humanoid Whole-Body Dexterous Loco-Manipulation of Heavy Objects}

\author{\IEEEauthorblockN{Haoyang He\IEEEauthorrefmark{1}\thanks{Correspondence to: haoyang@fieldai.com},
Jay Karhade\IEEEauthorrefmark{2},
Karan Khanna\IEEEauthorrefmark{2},
Jinyao Zhou\IEEEauthorrefmark{2},
Abhishek Iyer\IEEEauthorrefmark{1},
Ali-akbar Agha-mohammadi\IEEEauthorrefmark{1},\\
Sebastian Scherer\IEEEauthorrefmark{1}\IEEEauthorrefmark{2},
Xue Bin Peng\IEEEauthorrefmark{3},
Jay Patrikar\IEEEauthorrefmark{1},
Dong-Ki Kim\IEEEauthorrefmark{1},
and Shayegan Omidshafiei\IEEEauthorrefmark{1}}
\IEEEauthorblockA{\IEEEauthorrefmark{1}FieldAI\quad
\IEEEauthorrefmark{2}Carnegie Mellon University\quad
\IEEEauthorrefmark{3}Simon Fraser University}
}

\IEEEaftertitletext{\centering
\includegraphics[width=\textwidth]{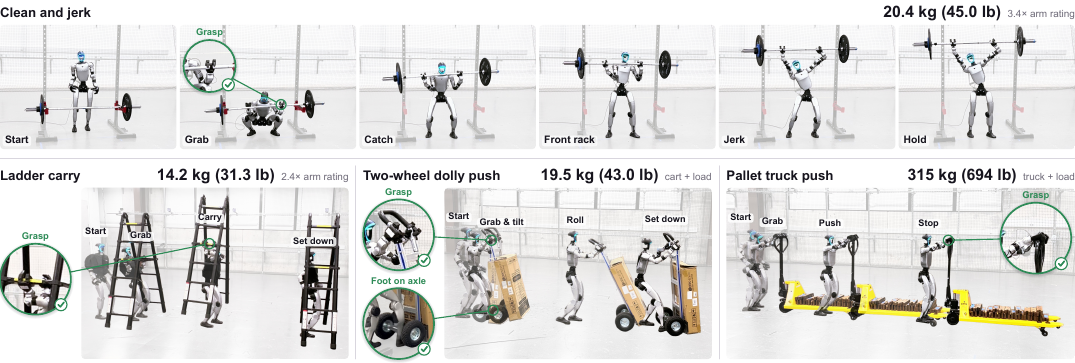}
\captionof{figure}{
\textbf{\coolname autonomously performs heavy-object manipulation on a standard Unitree G1 humanoid with Dex3-1 hands, coordinating dexterous grasps with whole-body motion:} a 20.4\,kg clean and jerk, a 14.2\,kg ladder carry, a 19.5\,kg two-wheel dolly push and a 315\,kg pallet-truck push.
}
\label{fig:teaser}
\vspace{0.5em}
}

\maketitle

\begin{abstract}
Recent advances in humanoid whole-body control have enabled robots to reproduce diverse human motions, yet dexterously manipulating heavy objects remains a significant challenge.
Heavy loads push a humanoid against its hardware limits in two ways: joint torques can exceed their limits, and even below them, sustained load heats the motors until they shut down mid-task.
To enable humanoids to manipulate heavy objects, we present \coolname, a general constraint-aware framework for whole-body dexterous loco-manipulation, which we apply to torque and thermal limits.
\coolname fuses separately pretrained whole-body and dexterous-hand priors in a dual-stream policy architecture. 
The model is fine-tuned jointly on constraint-aware reference motions, which are automatically refined so that no joint exceeds its torque and estimated thermal limits under load.
During fine-tuning, \coolname further accounts for the temperature of every body and finger motor using either a per-step control barrier filter or a Lagrangian bound on the expected thermal cost.
On an unmodified Unitree G1 humanoid with Dex3-1 hands, \coolname performs a clean and jerk with a 20.4\,kg barbell, carries a 14.2\,kg ladder, transports a 19.5\,kg dolly, and pushes a 315\,kg pallet truck. 
The lifted and carried masses all far exceed the manufacturer's payload rating.
\par Project website: \url{https://muscleman-robot.github.io}
\end{abstract}

\begin{figure*}[t]
 \centering
 \includegraphics[width=\textwidth]{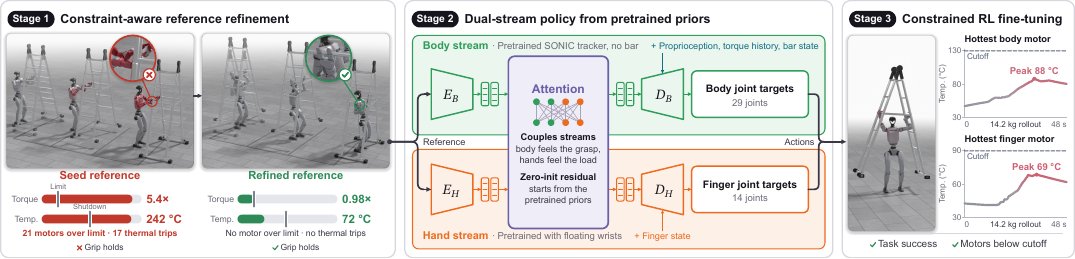}
 \caption{\textbf{\coolname processes reference motions with a constraint-aware reference refinement process, and assembles independently pretrained body and hand skills with constrained RL fine-tuning.} The humanoid-object interaction trajectory is refined from a seed reference to a torque- and thermal-constrained adaptation to obtain a simulation-verified motion under load. Body stream and hand stream are pretrained separately with body-only and hand-only data. A single multi-head attention block couples the latent tokens of the two streams and jointly trained with thermal-constrained PPO training.}
 \vspace{-0.5cm}
 \label{fig:method}
\end{figure*}

\section{Introduction}
\label{sec:intro}

Consider the clean and jerk in \cref{fig:teaser}.
It is a highly dynamic and unstable interaction with a heavy object that pushes the limits of what humans, and humanoids, can lift.
Weightlifters achieve this by loading the legs and core while keeping a stable grip on the bar.
This coupling between grasping and whole-body control under heavy load is well studied in humans~\cite{toussaint1998scaling}: the body adjusts its posture in anticipation of the load the hands will hold.
We seek to build a safe humanoid controller that can similarly manipulate heavy objects.

Humanoid motion trackers can now reproduce highly diverse human motion on real hardware~\cite{luo2026sonic}, and recent frameworks can also learn simple object interactions from human videos~\cite{xie2026grail,wang2026prism,wang2026vlk,chen2026scenebot}.
However, these methods rarely handle \emph{heavy} objects.
The reference motions used in these tracking frameworks are generally purely kinematic and carries no information about the load.
A policy that tracks it under a heavy payload can therefore demand more torque from the robot's weakest joints than they can supply.
Furthermore, only a few systems can effectively couple whole-body control with dexterous hands~\cite{li2026coordex}.
Without dexterous control, a robot must attach or brace a heavy object against its body instead of grasping it.
Real-world loco-manipulation on small humanoids rarely exceeds a few kilograms~\cite{zhao2025resmimic,yang2025omniretarget}.
Concurrent work carries loads of up to 12.25\,kg on a real robot~\cite{dang2026hulk}.
However, it attaches the loads at the wrists or presses against the torso with pre-placed objects, without acquiring a dexterous grasp.

Our key insight is that heavy dexterous loco-manipulation requires \textbf{whole-body and dexterous-hand control learned jointly under actuator constraints with refined reference motions}.
Under a heavy load, the movement of the body and the hands are tightly coupled, therefore they cannot be effectively trained separately.  
Yet data covering both are scarce, since whole-body motion data rarely include dexterous hands and hand-object data rarely include the body. Meanwhile, the motors that execute this task are limited by the heat they can sustain.
We present \coolname, a whole-body dexterous loco-manipulation framework that fuse separately pretrained body and hand control models, referred to as priors, and fine-tune them jointly on reference motions that are adapted to respect the robot's torque and thermal limits.
Additionally, we implement their thermal limits as constraints, independent of the payload, by posing the training procedure as a constrained Markov decision process, and solving it either with a control barrier function~\cite{ames2019cbf} or with a Lagrangian method~\cite{stooke2020pid}.

The core contributions of this work consist of:

\begin{itemize}
    \item \textbf{Autonomous Dexterous Heavy-Object Whole-Body Policy}: \coolname fuses separately pretrained whole-body and dexterous-hand priors through a zero-initialized attention block and fine-tunes them under heavy payloads.
    \item \textbf{Constraint-Aware Training Framework}: \coolname imposes actuator constraints at two levels: it refines reference motions so that no joint exceeds its torque and thermal limits under load. It then trains the policy under the thermal limits of every body and finger motor, using either a per-step control barrier filter or a Lagrangian bound on expected thermal cost.
    \item \textbf{Real-World Hardware Tests}: On a Unitree G1 with Dex3-1 hands, \coolname autonomously performs a 20.4\,kg clean-and-jerk, carries a 14.2\,kg ladder, transports a 19.5\,kg dolly, and pushes a 315\,kg pallet truck.
\end{itemize}

To our knowledge, these results are best in class for an unmodified Unitree G1 with Dex3-1 hands, far exceeding its rated payloads of 3\,kg per arm and 0.5\,kg per hand~\cite{unitreeG1Spec}.

\section{Problem Formulation}
\label{sec:method}
\label{sec:problem}
\label{sec:cmdp}

Heavy loads push robot actuators to their safety-critical limits.
Thus, we formulate safe heavy-object loco-manipulation
as a constrained Markov decision process (CMDP)~\cite{altman1999cmdp}, where the objective is to learn a policy that maximizes task return subject to a set of constraints $\{C_k\}$.
The state $s_t$ consists of the robot and object state, the current progress in the reference motion, 
and actuator states.
The action consists of joint pose targets and joint stiffness for variable impedance control~\cite{bogdanovic2020impedance}, which a PD controller converts into motor torques $\tau_t$.
The reward $r_t$ includes terms that encourage the robot and object to match their reference targets. 
The objective is defined as:
\begin{align}
\max_{\pi}\quad &\mathbb{E}_{\pi}\!\left[\sum_{t=0}^{H-1}\gamma^t r_t\right],
\text{s.t. } \mathcal C_k(\pi)\le d_k,
\forall k\in\mathcal K,
\label{eq:cmdp-generic}
\end{align}
where $H$ is the episode horizon, $\gamma$ is the discount factor, and $d_k$ is a bound on the constraint measure $\mathcal C_k(\pi)$.
In \cref{subsec:training}, \coolname implements the constraints using either a per-step barrier filter or a budget on the expected episode cost.

\section{\coolname: Constraint-Aware Refinement}
\label{subsec:reference}

\begin{figure}[t]
 \centering
 \includegraphics[width=\columnwidth]{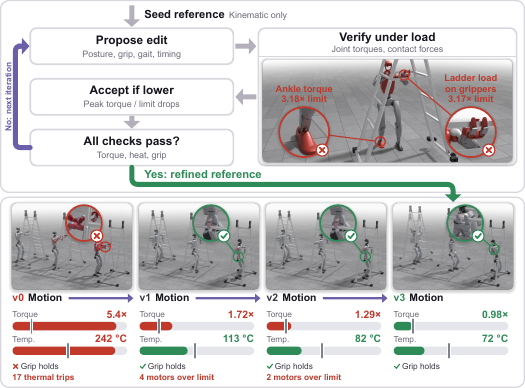}
 \caption{\textbf{Constraint-aware reference refinement.} \coolname proposes bounded edits to posture, grip, gait, and timing, then verifies estimated normalized peak torque demand and motor temperature under load.} 
 \label{fig:data}
 \vspace{-0.5cm}
\end{figure}
Heavy loads push the robot against its actuator limits in two ways:
1) an action output can require more torque than its motor can supply, and 2) sustained torque can overheat a motor that stays below its torque limit, triggering its firmware to shut down the robot mid-task.
In our early hardware trials, policies that handled heavy loads in simulation often failed on the real robot at far lighter loads because the waist and finger motors overheated.
\coolname therefore imposes constraints on the torque and thermal limits on the reference motion before training, and thermal limits on every motor during training.

The policy tracks a kinematic reference motion of the robot and object, such as motion clips retargeted from human videos~\cite{xie2026cari4d} or agentic motion generation methods~\cite{parameswaran2026humotar, openai2026gpt6astra}.
A kinematic reference ignores the load, so it can place the hands away from their intended contact points and require more torque than the motors can supply under load. 
Stage~1 of \coolname automatically refines this seed motion into a reference verified under load (see  \cref{fig:method}).
As detailed in \cref{fig:data}, the refinement process proposes bounded edits to posture, grip, gait, and timing, then evaluates each candidate's contact forces, torque demand, and motor heating.
Over successive iterations, the normalized peak torque and estimated motor temperatures decrease below their respective limits.

\textbf{Motor thermal model.}
Let $\mathcal J_B$ and $\mathcal J_H$ denote the body and finger joints, respectively. We estimate the temperature $T_{j,t}$ of every motor $j\in\mathcal J=\mathcal J_B\cup\mathcal J_H$.
\label{sec:thermal}
Temperature evolves under the torque-squared heating model of~\cite{muller2026olaf}:
\begin{equation}
T_{j,t+1}=T_{j,t}+\frac{\Delta t}{c_j}
\left[k_j(A\tau_t)_j^2-(T_{j,t}-T_j^{\rm amb})\right],
\label{eq:thermal}
\end{equation}
where $k_j$ is the heating gain, $c_j$ the cooling time constant, $T_j^{\rm amb}$ the idle temperature, and $A$ couples the torques of linked waist and ankle actuators.
We fit separate parameters for body and finger motors from hardware logs. 

\textbf{Refinement.} We impose the constraints via the normalized peak torque $\rho$ and estimated peak thermal load $\Theta$ of a reference $\xi=\{(q_t,X^o_t,c_t)\}_{t=1}^{T}$ of robot configuration, object pose, and contact state under payload $m$, which satisfies every body joint's limit when $\rho\le 1$. We refine the reference iteratively:
\begin{align}
&\rho(\xi,m)
=\min_{(\tau,f)\in\mathcal F(\xi,m)}
\max_{\substack{t=1,\ldots,T\\j\in\mathcal J_B}}
\frac{|\tau_{j,t}|}{\bar\tau_j},
\label{eq:capacity}\\
&\xi^{k+1}\approx\operatorname*{arg\,min}_{\xi\in\mathcal N(\xi^k)}
\bigl[\rho(\xi,m)+\lambda_{\mathrm{th}}\Theta(\xi,m)\!+\!\lambda_D D(\xi,\xi_{\rm ret})\bigr],
\label{eq:reference-update}
\end{align}
where $\bar\tau_j$ is the torque limit of joint $j$, $D$ penalizes deviation from the initial reference $\xi_{\rm ret}$, and $\mathcal N(\xi^k)$ bounds each edit.
The thermal term $\Theta(\xi,m)$ estimates heating from the candidate's torque history under payload $m$.
The verifier solves for feasible torques and contact forces in $\mathcal F(\xi,m)$ under coupled robot--object dynamics and sets $\rho=+\infty$ if no solution exists.
The search accepts edits that reduce the refinement objective and returns to the last accepted reference when an edit fails.
Upon failure, an agent generates an improved seed reference using the constraint violation traces, as illustrated by the v0-to-v1 refinement in \cref{fig:data}.
The final reference passes the checks in \cref{fig:data} when the contacts support the load, $\rho\le 1$, and the estimated motor temperatures stay below their trip limits. 

\section{\coolname: Dual-Stream Architecture}
\label{subsec:architecture}
\label{sec:policy}

Heavy dexterous loco-manipulation requires two skills that must work tightly together in precise coordination: whole-body tracking under a shifting load, and grasping through contact.
Data needed to learn the two skills often come from separate sources, since whole-body motion data rarely include dexterous hands, hand-object data rarely include the body, and data covering both are scarce.
Learning both from scratch entangles their failures, as a fall ends the episode before the hands learn to grasp.
Yet under load each skill depends on the other, as humans adjust grip forces and body pose according to the load they carry~\cite{flanagan1994grip}.
Thus, Stage~2 of \coolname pretrains separate body and hand streams on their respective datasets, then fuses and jointly fine-tunes them under load (see \cref{fig:method}).

\textbf{Pretrained priors.} We warm-start the body stream from SONIC~\cite{luo2026sonic}, a whole-body tracker trained on large-scale motion capture.
We pretrain the hand stream as two floating Dex3 hands with force-limited wrists. The hands learn to grasp the object independent of the whole-body balance.

\textbf{Fusion.} The two streams exchange information before decoding the action for coordination.
Encoders $E_B$ and $E_H$ map the body reference and the hand and object reference to tokens $z_B$ and $z_H$, and one residual self-attention block $\mathcal{A}$ fuses the two streams. 
Its output projection is zero-initialized so that fine-tuning starts exactly from the two priors.
Decoders $D_B$ and $D_H$ turn the fused tokens into body and finger joint targets. 
Fixed PD gains are too soft to hold a heavy load and too stiff to absorb contact, so a shared head also outputs log-stiffness adjustments $\sigma$ that exponentially scale each joint's gains~\cite{bogdanovic2020impedance}. 
Since stiffness sets the torque commanded, this enables the policy to trade stiffness against heat.

\begingroup
\newlength{\resultdecimal}
\newlength{\resultinteger}
\newcommand{\resultdivider}{\kern0.65pt{\color{black!30}\vrule width 0.35pt height 1ex}\kern0.65pt}
\newcommand{\resultcell}[2]{\makebox[\resultdecimal][r]{\textbf{#1}}\resultdivider
  \makebox[\resultinteger][r]{\color{black!60}#2}}
\newcommand{\resultwinner}[1]{{\setlength{\fboxsep}{0pt}\colorbox{trialcool!18}{\makebox[\resultdecimal][r]{\strut#1}}}}
\newcommand{\resultlayout}{\scriptsize
  \settowidth{\resultdecimal}{\textbf{00.0}}\settowidth{\resultinteger}{100}\setlength{\tabcolsep}{1.55pt}\renewcommand{\arraystretch}{1.05}}

\begin{table*}[t]
\caption{Simulation comparison with baselines and hardware results. Entries are \textbf{task success} $|$ constraint satisfaction (\%).}
\vspace{-0.2cm}
\label{tab:main_results}
\centering
\resultlayout
\begin{tabular*}{\textwidth}{@{\extracolsep{\fill}}l ccc@{\hspace{5pt}}ccc@{\hspace{5pt}}ccc@{\hspace{5pt}}ccc@{}}
\toprule
Method & \multicolumn{3}{c}{\taskicon{\iconbarbell}\ Barbell} & \multicolumn{3}{c}{\taskicon{\iconladder}\ Ladder} & \multicolumn{3}{c}{\taskicon{\icondolly}\ Dolly} & \multicolumn{3}{c}{\taskicon{\iconpallet}\ Pallet truck} \\
\cmidrule(lr){2-4}\cmidrule(lr){5-7}\cmidrule(lr){8-10}\cmidrule(l){11-13}
Payload (kg) & 0.5 & 6.8 & 20.4 & 0.5 & 6.8 & 14.2 & 10.5 & 19.5 & 25.0 & 62.1 & 130.2 & 243.6 \\
\midrule
\multicolumn{13}{@{}l}{\textit{Simulation, averaged over 3 seeds}} \\
\quad MLP &
  \resultcell{0}{60} & \resultcell{0}{39} & \resultcell{0}{36} &
  \resultcell{0}{100} & \resultcell{0}{100} & \resultcell{0}{100} &
  \resultcell{0}{76} & \resultcell{0}{56} & \resultcell{0}{61} &
  \resultcell{0}{100} & \resultcell{0}{100} & \resultcell{0}{100} \\
\quad SONIC + binary grasp &
  \resultcell{46.4}{69} & \resultcell{0}{99} & \resultcell{0}{100} &
  \resultcell{0}{97} & \resultcell{0}{99} & \resultcell{0}{100} &
  \resultcell{53.6}{63} & \resultcell{0}{31} & \resultcell{0}{31} &
  \resultcell{0}{70} & \resultcell{0}{64} & \resultcell{0}{88} \\
\quad GRAIL (finetuned) &
  \resultcell{0}{99} & \resultcell{0}{100} & \resultcell{0}{100} &
  \resultcell{0}{100} & \resultcell{0}{100} & \resultcell{0}{100} &
  \resultcell{0}{90} & \resultcell{0}{86} & \resultcell{0}{93} &
  \resultcell{0}{100} & \resultcell{0}{94} & \resultcell{0}{100} \\
\quad GRAIL (from scratch) &
  \resultcell{49}{97} & \resultcell{0}{100} & \resultcell{0}{100} &
  \resultcell{0}{74} & \resultcell{0}{99} & \resultcell{0}{100} &
  \resultcell{4.2}{73} & \resultcell{0}{38} & \resultcell{0}{33} &
  \resultcell{0}{94} & \resultcell{0}{96} & \resultcell{0}{88} \\
\rowcolor{trialcool!10}[2.5pt][2.5pt]\quad \coolname &
  \resultcell{93.2}{99} & \resultcell{87}{100} & \resultcell{65.6}{100} &
  \resultcell{98.6}{100} & \resultcell{98.6}{100} & \resultcell{98.6}{100} &
  \resultcell{91.1}{99} & \resultcell{59.9}{100} & \resultcell{17.7}{100} &
  \resultcell{83.3}{100} & \resultcell{18.3}{100} & \resultcell{0}{100} \\
\midrule
\multicolumn{13}{@{}l}{\textit{Hardware, \% of five trials}$^{*}$} \\
\rowcolor{trialcool!10}[2.5pt][2.5pt]\quad \coolname &
  \multicolumn{3}{c}{\resultcell{60}{80}\kern3pt{\color{black!60}(15.9\,kg)}} &
  \multicolumn{3}{c}{\resultcell{100}{100}\kern3pt{\color{black!60}(14.2\,kg)}} &
  \multicolumn{3}{c}{\resultcell{80}{100}\kern3pt{\color{black!60}(19.5\,kg)}} &
  \multicolumn{3}{c}{\resultcell{80}{100}\kern3pt{\color{black!60}(186.5\,kg)}} \\
\quad Max. \coolname{} success &
  \multicolumn{3}{c}{20.4\,kg} &
  \multicolumn{3}{c}{14.2\,kg} &
  \multicolumn{3}{c}{19.5\,kg} &
  \multicolumn{3}{c}{315\,kg} \\
\bottomrule
\end{tabular*}
\par\smallskip
{\scriptsize\raggedright $^{*}$ Given the safety-critical nature of heavy-load trials, we ran hardware tests only for the methods and payloads where it was safe to do so.\par}
\vspace{-0.4cm}
\end{table*}
\endgroup

\section{\coolname: Constraint-Aware Training}
\label{sec:thermal-constraints}
\label{sec:saferl}
\label{subsec:training}

Stage~3 of \coolname fine-tunes the policy under constraints (see \cref{fig:method}), and solves them with different methods. In particular, we focus on the temperature constraint because reaching a motor's trip temperature terminates the episode, reflecting the firmware-induced motor shutdown on the robot.

\textbf{\coolname-Base} is our unconstrained reference. This variant adds fixed-weight penalties that grow quadratically as each motor approaches its trip temperature.

\textbf{\coolname-CBF}
\label{subsec:thermal_cbf}
uses a per-step torque filter to bound each motor temperature by a guard $T_j^{\rm g}$, which is specified to be below its trip temperature,
\begin{equation}
T_{j,t}\le T_j^{\rm g}
\quad\text{for all motors }j\text{ and steps }t.
\label{eq:cmdp-guard}
\end{equation}
We use a control barrier function~\cite{ames2019cbf} with $h_j(T)=T_j^{\rm g}-T$, requiring $h_j(T_{j,t+1})\ge(1-\kappa_j\Delta t)h_j(T_{j,t})$.
For $0<\kappa_j\Delta t\le 1$, this preserves the guard in the thermal model from an initial temperature within the guard.
Substituting \cref{eq:thermal} gives the cap on $\lvert(A\tau_t)_j\rvert$,
\begin{equation}
u_j^{\max}(T)=
\sqrt{\frac{\max\!\{0,\,\kappa_j c_j h_j(T)+T-T_j^{\rm amb}\}}{k_j}}.
\label{eq:thermal-torque-cap}
\end{equation}
with $\kappa_j$ chosen so that the bound reaches zero at the trip temperature.
At each step, a filter predicts the PD torque for the policy's position target, scales it to the bound with a shared scale for coupled actuators, and solves for the position target that produces the scaled torque.
The filter runs during training and at deployment, using simulated temperatures in simulation and measured temperatures on hardware during deployment.

\textbf{\coolname-Lagrangian}
\label{subsec:lagrangian}
groups body and finger motors separately as their trip temperatures differ. It bounds the expected undiscounted episode cost of each group
as:
\begin{equation}
\mathcal C_g(\pi)=\mathbb{E}_{\pi}[C_g]\le d_g
\quad\text{for all groups }g,
\label{eq:cmdp-budget}
\end{equation}
where $c_{g,t}$ sums the same quadratic penalties over group $g$ and adds a fixed cost when a motor in that group trips.
We use Lagrangian PPO~\cite{schulman2017ppo,stooke2020pid}, training a cost critic per group and combining the normalized reward and cost advantages in the PPO surrogate as:
\begin{equation}
A_{\rm mix}=
\frac{A_r-\sum_g\lambda_g A_{c,g}}{1+\sum_g\lambda_g}.
\label{eq:lagrangian-advantage}
\end{equation}
A PI controller updates each nonnegative multiplier $\lambda_g$ after rollouts with completed episodes, using the difference between the smoothed mean episode cost and $d_g$.

\section{Evaluation}
\label{sec:experiments}

We evaluate \coolname on four heavy-object tasks in simulation and on hardware, and compare it against competitive motion-tracking and loco-manipulation baselines.

\textbf{Tasks.} We evaluate four heavy-object tasks on an unmodified Unitree G1 EDU with Dex3-1 hands, with payload rating of 3\,kg per arm and 0.5\,kg per hand, in Isaac Lab simulation and on hardware: a barbell clean and jerk, a ladder carry, a two-wheel dolly transport, and a pallet truck push.
A clean and jerk succeeds on a standing, level, and still overhead hold for 3\,s, following criteria adapted from Olympic rules~\cite{iwf2025tcrr}. 
The transport tasks succeed on its task-specific grasp or support, travel, and release or set-down, over a route of 3\,m.
We report the mass of the entire object moved for loaded tasks. 

\textbf{Baselines.} 
An MLP trained from scratch on the refined reference has no pretrained priors.
SONIC~\cite{luo2026sonic} keeps the whole-body prior, and we replace the dexterous hand stream with a learned binary grasp.
GRAIL~\cite{xie2026grail} learns loco-manipulation through a pretrained hierarchy, which we use either as released or on a SONIC prior with a freshly trained adaptor.
We compare them with \coolname-Base, which uses fixed thermal penalties, and with \coolname-CBF and \coolname-Lagrangian, which we investigate on every task.

\textbf{Metrics.} We report task success and constraint satisfaction. Constraint satisfaction is the share of trials with no recorded thermal violation through the end of the trial. Task success requires both task completion and constraint satisfaction in the same trial, as a violation of the thermal constraint result either in the firmware disabling the robot for further controls.

\section{Results}
\begingroup
\newcommand{\resultdivider}{\kern0.65pt{\color{black!30}\vrule width 0.35pt height 1ex}\kern0.65pt}
\newcommand{\resultcell}[2]{\makebox[\resultdecimal][r]{\textbf{#1}}\resultdivider
  \makebox[\resultinteger][r]{\color{black!60}#2}}
\newcommand{\resultwinner}[1]{{\setlength{\fboxsep}{0pt}\colorbox{trialcool!18}{\makebox[\resultdecimal][r]{\strut#1}}}}
\newcommand{\resultlayout}{\scriptsize
  \settowidth{\resultdecimal}{\textbf{00.0}}\settowidth{\resultinteger}{100}\setlength{\tabcolsep}{1.55pt}\renewcommand{\arraystretch}{1.05}}

\begin{table*}[t]
\caption{Simulation and hardware ablations. Entries are \textbf{task success} $|$ constraint satisfaction (\%).}
\vspace{-0.15cm}
\label{tab:ablation_results}
\centering
\resultlayout
\begin{tabular*}{\textwidth}{@{\extracolsep{\fill}}l ccc@{\hspace{5pt}}ccc@{\hspace{5pt}}ccc@{\hspace{5pt}}ccc@{}}
\toprule
Method & \multicolumn{3}{c}{\taskicon{\iconbarbell}\ Barbell} & \multicolumn{3}{c}{\taskicon{\iconladder}\ Ladder} & \multicolumn{3}{c}{\taskicon{\icondolly}\ Dolly} & \multicolumn{3}{c}{\taskicon{\iconpallet}\ Pallet truck} \\
\cmidrule(lr){2-4}\cmidrule(lr){5-7}\cmidrule(lr){8-10}\cmidrule(l){11-13}
Payload (kg) & 0.5 & 6.8 & 20.4 & 0.5 & 6.8 & 14.2 & 10.5 & 19.5 & 25.0 & 62.1 & 130.2 & 243.6 \\
\midrule
\multicolumn{13}{@{}l}{\textit{Simulation, constraint-aware variants, averaged over 3 seeds}} \\
\quad \coolname-Base &
  \resultcell{85.4}{98} & \resultcell{67.7}{74} & \resultcell{0}{99} &
  \resultcell{91.7}{94} & \resultcell{79.9}{81} & \resultcell{27.8}{50} &
  \resultcell{91.1}{96} & \resultcell{44.8}{89} & \resultcell{9.4}{70} &
  \resultcell{46.7}{68} & \resultcell{0}{78} & \resultcell{0}{95} \\
\quad \coolname-Lagrangian &
  \resultcell{\resultwinner{93.2}}{99} & \resultcell{72.9}{85} & \resultcell{46.4}{82} &
  \resultcell{74.3}{81} & \resultcell{67.4}{75} & \resultcell{34}{90} &
  \resultcell{\resultwinner{91.1}}{99} & \resultcell{26.6}{95} & \resultcell{13}{65} &
  \resultcell{71.7}{80} & \resultcell{16.7}{80} & \resultcell{0}{90} \\
\quad \coolname-CBF &
  \resultcell{91.7}{100} & \resultcell{\resultwinner{87}}{100} & \resultcell{\resultwinner{65.6}}{100} &
  \resultcell{\resultwinner{98.6}}{100} & \resultcell{\resultwinner{98.6}}{100} & \resultcell{\resultwinner{98.6}}{100} &
  \resultcell{90.6}{100} & \resultcell{\resultwinner{59.9}}{100} & \resultcell{\resultwinner{17.7}}{100} &
  \resultcell{\resultwinner{83.3}}{100} & \resultcell{\resultwinner{18.3}}{100} & \resultcell{0}{100} \\
\cmidrule(l){1-13}
\multicolumn{13}{@{}l}{\quad\textit{Ablations of \coolname-Base}} \\
\quad $(-)$ task pretraining &
  \resultcell{0}{38} & \resultcell{0}{88} & \resultcell{0}{88} &
  \resultcell{89.6}{100} & \resultcell{0}{100} & \resultcell{0}{100} &
  \resultcell{0}{84} & \resultcell{0}{69} & \resultcell{0}{83} &
  \resultcell{0}{100} & \resultcell{0}{100} & \resultcell{0}{100} \\
\quad $(-)$ refinement &
  \resultcell{2.8}{100} & \resultcell{0}{100} & \resultcell{0}{100} &
  \resultcell{0}{99} & \resultcell{0}{98} & \resultcell{0}{99} &
  \resultcell{1.6}{94} & \resultcell{0}{45} & \resultcell{0}{33} &
  \resultcell{0}{100} & \resultcell{0}{95} & \resultcell{0}{100} \\
\midrule
\multicolumn{13}{@{}l}{\textit{Hardware, \% of five trials}} \\
\quad \coolname-Base &
  \multicolumn{3}{c}{\resultcell{0}{20}\kern3pt{\color{black!60}(15.9\,kg)}} &
  \multicolumn{3}{c}{\resultcell{0}{0}\kern3pt{\color{black!60}(14.2\,kg)}} &
  \multicolumn{3}{c}{\resultcell{0}{0}\kern3pt{\color{black!60}(19.5\,kg)}} &
  \multicolumn{3}{c}{\resultcell{0}{60}\kern3pt{\color{black!60}(186.5\,kg)}} \\
\quad \coolname-Lagrangian &
  \multicolumn{3}{c}{\resultcell{\resultwinner{60}}{80}\kern3pt{\color{black!60}(15.9\,kg)}} &
  \multicolumn{3}{c}{\resultcell{40}{80}\kern3pt{\color{black!60}(14.2\,kg)}} &
  \multicolumn{3}{c}{\resultcell{20}{40}\kern3pt{\color{black!60}(19.5\,kg)}} &
  \multicolumn{3}{c}{\resultcell{20}{80}\kern3pt{\color{black!60}(186.5\,kg)}} \\
\quad \coolname-CBF &
  \multicolumn{3}{c}{\resultcell{0}{100}\kern3pt{\color{black!60}(15.9\,kg)}} &
  \multicolumn{3}{c}{\resultcell{\resultwinner{100}}{100}\kern3pt{\color{black!60}(14.2\,kg)}} &
  \multicolumn{3}{c}{\resultcell{\resultwinner{80}}{100}\kern3pt{\color{black!60}(19.5\,kg)}} &
  \multicolumn{3}{c}{\resultcell{\resultwinner{80}}{100}\kern3pt{\color{black!60}(186.5\,kg)}} \\
\bottomrule
\end{tabular*}
\par\smallskip
{\scriptsize\raggedright 
In the variant and hardware blocks, blue marks the highest task success. Constraint satisfcation break ties.\par}
\vspace{-0.2cm}
\end{table*}
\endgroup

\label{sec:results}

\begin{figure}[t]
  \centering
  \includegraphics[width=\columnwidth]{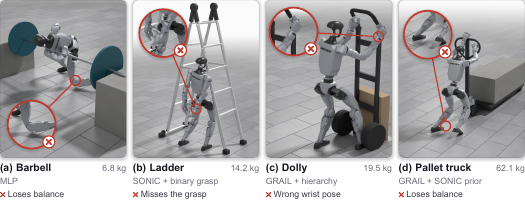}
  \caption{\textbf{Representative baseline failure modes in simulation.} (a) Whole-body balance is lost. (b) Grasp is missed. (c) Wrong wrist pose disallows grasp. (d) Whole-body balance is lost under sustained load.}
  \vspace{-0.5cm}
  \label{fig:baseline_failures}
\end{figure}

\textbf{Q1. Why do methods that only track human motion fail on heavy objects?}
We first compare \coolname with the four baselines of \cref{sec:experiments} in simulation (\cref{tab:main_results}).
SONIC and GRAIL build on large-scale human motion priors, which let them reproduce the reference motion closely enough to succeed in some tasks at the lightest loads; once the load becomes substantial, however, every baseline fails.
Although baselines fail at different stages (\cref{fig:baseline_failures}), the cause is shared: a prior learned from human motion carries no information about the load, so the policy cannot rebalance its body or adjust its grasp as the object grows heavier.
\coolname, which learns this coordination under load, keeps succeeding as the payload increases. 
This capability transfers to the real world, where \coolname succeeds repeatedly on every task (\cref{tab:main_results}).
Demonstration runs on the robot successfully cleans and jerks 20.4\,kg overhead, carries the ladder, wheels the dolly, and pushes a 315\,kg pallet truck across the full 3\,m route.

\textbf{Q2. How does refining the reference for torque and thermal limits help the policy learn under heavy load?}
A reference motion from human data is purely kinematic, so under load it can ask the robot for more than its motors can deliver.
The unrefined ladder reference in \cref{fig:data} demands 5.4 times the torque limit of its most loaded joint and heats a motor to an estimated 242\,$^{\circ}$C, far past its trip temperature, and refinement decreases them to 0.98 and 72\,$^{\circ}$C.
To measure what this enables, we train \coolname-Base on the unrefined references (\cref{tab:ablation_results}).
Without refinement, the policy barely learns: it succeeds in 2.8\% and 1.6\% of trials at the lightest barbell and dolly loads and fails everywhere else, including the 0.5\,kg ladder that \coolname-Base carries in 91.7\% of trials.
The collapse is caused by conflicting objectives: the tracking rewards encourage the policy to follow a motion its motors cannot execute, and carrying the load requires deviating from it.
Refinement removes this conflict before training begins. 

\begin{figure}[t]
  \centering
  \includegraphics[width=\columnwidth]{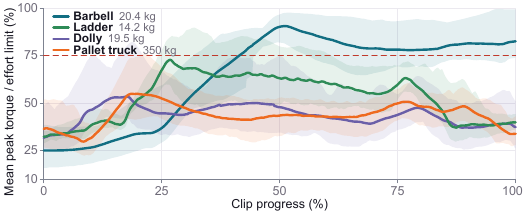}
  \caption{\textbf{Torque utilization during simulated CBF executions.} Curves show the mean and the range of peak torque utilization over all joints across runs.
  }
  \label{fig:cbf_torque_utilisation}
  \vspace{-0.5cm}
\end{figure}

\textbf{Q3. How do pretrained streams help joint fine-tuning under heavy load?}
Task pretraining warm-starts joint fine-tuning from a body stream that already 
tracks the motion and a hand stream that already grasp the object. 
We initialize \coolname-Base from the general SONIC body prior and an untrained hand stream (\cref{tab:ablation_results}).
The resulting policy carries the 0.5\,kg ladder in 89.6\% of trials but succeeds nowhere else, not even at the lightest barbell and dolly loads, where \coolname-Base succeeds in 85.4\% and 91.1\% of trials.
Even with a general body prior, the policy struggles to learn complex skills such as grasping without task priors, and the grasp must be correct before the body can carry any load.
Pretraining gives joint fine-tuning both skills of grasping the object and tracking the motion from the start.

\textbf{Q4. What are the tradeoffs between task success rate and constraint satisfaction as payload grows?}
At heavy loads, the thermal constraints raise task success instead of costing it.
\cref{tab:ablation_results} compares the three variants as the payload's mass increases.
Without constraints, \coolname-Base overheats more often under heavier loads: on the ladder, its constraint satisfaction roughly halves from the lightest to the heaviest load, and its success falls with it.
\coolname-CBF never violates a thermal limit, yet it achieves the highest success at the heaviest load of every task, carrying the 14.2\,kg ladder in 98.6\% of trials where Base succeeds in 27.8\%.
\coolname-Lagrangian, which bounds only the expected thermal cost, sits between the two, improving on Base over all high loads but falling behind \coolname-CBF in simulation.
Since motor overheating ends the episode, a policy that overheats loses episodes progressing through the full tasks, whereas one that stays within its limits keeps learning the full episodes with heavier loads.
At light loads, the three variants perform similarly, as constraints cost little where heat is not the bottleneck.

\textbf{Q5. How does each thermal constraint hold up in sim-to-real transfer?}
\coolname-CBF transfers on the three transport tasks but fails on the barbell, where \coolname-Lagrangian succeeds, and the difference follows the torque each task demands from the fingers.
On hardware, CBF succeeds far more often than Lagrangian on the ladder, dolly, and pallet truck, without a single thermal violation (\cref{tab:ablation_results}).
\coolname-Base succeeds in no hardware trial on any task, because every trial it completes violates a thermal limit.
On the barbell, the order flips: Lagrangian succeeds in most trials and CBF in none.
\cref{fig:cbf_torque_utilisation} shows why: in simulation, the barbell lift keeps the mean peak torque above 75\% of the effort limit for the second half of the motion, whereas no transport task crosses that line.
On hardware, the barrier acts on measured temperatures, which can rise faster than the thermal model predicts, so during the pull it caps the thumb torque below its nominal limit.
The loaded bar then back-drives the thumb and the grasp gives way.
Lagrangian constrains the expected thermal cost only during training and leaves the nominal torque limit available at deployment, enabling the robot to complete the lift.
A per-step barrier therefore suits tasks with sustained moderate torque, and an expected-cost constraint suits tasks that push the motors near their limits.

\section{Conclusion}
\label{sec:conclusion}

We presented \coolname, a whole-body dexterous loco-manipulation framework that treats heavy-object manipulation as coupled skills under actuator constraints.
\coolname fuses separately pretrained body and hand priors, fine-tunes them jointly on references refined under actuator constraints, and enforces them during training. 
On an unmodified G1 with Dex3-1 hands, \coolname show task success with a 20.4\,kg barbell, a 14.2\,kg ladder, a 19.5\,kg dolly, and a 315\,kg pallet truck. 
\coolname opens up the potentials in using commercially available humanoids for physically demanding material handling tasks far exceeding their payload ratings.


\begin{thebibliography}{22}
\providecommand{\natexlab}[1]{#1}
\providecommand{\url}[1]{\texttt{#1}}
\expandafter\ifx\csname urlstyle\endcsname\relax
  \providecommand{\doi}[1]{doi: #1}\else
  \providecommand{\doi}{doi: \begingroup \urlstyle{rm}\Url}\fi

\bibitem[Altman(1999)]{altman1999cmdp}
Eitan Altman.
\newblock \emph{Constrained {Markov} Decision Processes}.
\newblock Chapman and Hall/CRC, 1999.

\bibitem[Ames et~al.(2019)Ames, Coogan, Egerstedt, Notomista, Sreenath, and
  Tabuada]{ames2019cbf}
Aaron~D. Ames, Samuel Coogan, Magnus Egerstedt, Gennaro Notomista, Koushil
  Sreenath, and Paulo Tabuada.
\newblock Control barrier functions: Theory and applications.
\newblock In \emph{European Control Conference (ECC)}, 2019.

\bibitem[Bogdanovic et~al.(2020)Bogdanovic, Khadiv, and
  Righetti]{bogdanovic2020impedance}
Miroslav Bogdanovic, Majid Khadiv, and Ludovic Righetti.
\newblock Learning variable impedance control for contact sensitive tasks.
\newblock \emph{IEEE Robotics and Automation Letters}, 5\penalty0 (4):\penalty0
  6129--6136, 2020.
\newblock \doi{10.1109/LRA.2020.3011379}.
\newblock URL \url{https://arxiv.org/abs/1907.07500}.

\bibitem[Chen et~al.(2026)Chen, Zhao, Wu, Li, Shi, and Liu]{chen2026scenebot}
Sirui Chen, Shibo Zhao, Zhen Wu, Jiaman Li, Guanya Shi, and C.~Karen Liu.
\newblock {SceneBot}: Contact-prompted general humanoid whole body tracking
  with scene-interaction.
\newblock \emph{arXiv preprint arXiv:2606.27581}, 2026.

\bibitem[Dang et~al.(2026)Dang, Flores~Alvarez, Chen, Mc~Gartoll, Sun, Ames,
  Fazeli, and Nambi]{dang2026hulk}
An~Dang, Arturo Flores~Alvarez, Yu-Ming Chen, Conor Mc~Gartoll, Helen Sun,
  Aaron Ames, Nima Fazeli, and Manikantan Nambi.
\newblock {HULK}: Learning whole-body forceful loco-manipulation for humanoids.
\newblock \emph{arXiv preprint arXiv:2610.08970}, 2026.

\bibitem[Flanagan and Tresilian(1994)]{flanagan1994grip}
James~Randall Flanagan and James~R Tresilian.
\newblock Grip-load force coupling: a general control strategy for transporting
  objects.
\newblock \emph{Journal of Experimental Psychology: Human Perception and
  Performance}, 20\penalty0 (5):\penalty0 944, 1994.

\bibitem[{International Weightlifting Federation}(2025)]{iwf2025tcrr}
{International Weightlifting Federation}.
\newblock Technical and competition rules and regulations 2025, 2025.
\newblock URL \url{https://iwf.sport/downloads/?did=598}.
\newblock Official download-center edition labeled as of 5 November 2025.

\bibitem[Li et~al.(2026)Li, Li, Wei, Yao, Li, and Ding]{li2026coordex}
Sikai Li, Shuning Li, Zhenyu Wei, Yunchao Yao, Chenran Li, and Mingyu Ding.
\newblock Coordex: Coordinating body and hand priors for continuous dexterous
  humanoid loco-manipulation.
\newblock \emph{arXiv preprint arXiv:2606.23680}, 2026.

\bibitem[Luo et~al.(2026)Luo, Yuan, Wang, Li, Casta{\~n}eda, Chen, Cao, Li,
  Minor, Ben, et~al.]{luo2026sonic}
Zhengyi Luo, Ye~Yuan, Tingwu Wang, Chenran Li, Fernando Casta{\~n}eda, Sirui
  Chen, Zi-Ang Cao, Jiefeng Li, David Minor, Qingwei Ben, et~al.
\newblock Sonic: Supersizing motion tracking for natural humanoid whole-body
  control.
\newblock \emph{Science Robotics}, 11\penalty0 (117):\penalty0 eaed4592, 2026.

\bibitem[M{\"u}ller et~al.(2026)M{\"u}ller, Knoop, Mylonopoulos, Serifi,
  Hopkins, Grandia, and B{\"a}cher]{muller2026olaf}
David M{\"u}ller, Espen Knoop, Dario Mylonopoulos, Agon Serifi, Michael~A.
  Hopkins, Ruben Grandia, and Moritz B{\"a}cher.
\newblock Olaf: Bringing an animated character to life in the physical world.
\newblock \emph{arXiv preprint arXiv:2512.16705}, 2026.
\newblock URL \url{https://arxiv.org/abs/2512.16705}.
\newblock Version 2.

\bibitem[{OpenAI}(2026)]{openai2026gpt6astra}
{OpenAI}.
\newblock {GPT-6 Astra}: A new generation of intelligence, September 2026.
\newblock URL \url{https://openai.com/index/gpt-6-astra/}.

\bibitem[Palghat~Parameswaran et~al.(2026)Palghat~Parameswaran, Karhade, He,
  Peri, Patrikar, Kim, Omidshafiei, Scherer, and
  Ramanan]{parameswaran2026humotar}
Narayanan Palghat~Parameswaran, Jay Karhade, Haoyang He, Neehar Peri, Jay
  Patrikar, Dong-Ki Kim, Shayegan Omidshafiei, Sebastian Scherer, and Deva
  Ramanan.
\newblock Retargeting through reasoning for humanoid–object interaction.
\newblock Project blog, 2026.
\newblock URL
  \url{https://narayananpp.github.io/semantic-humanoid-retargeting-blog/}.

\bibitem[Schulman et~al.(2017)Schulman, Wolski, Dhariwal, Radford, and
  Klimov]{schulman2017ppo}
John Schulman, Filip Wolski, Prafulla Dhariwal, Alec Radford, and Oleg Klimov.
\newblock Proximal policy optimization algorithms.
\newblock \emph{arXiv preprint arXiv:1707.06347}, 2017.
\newblock URL \url{https://arxiv.org/abs/1707.06347}.

\bibitem[Stooke et~al.(2020)Stooke, Achiam, and Abbeel]{stooke2020pid}
Adam Stooke, Joshua Achiam, and Pieter Abbeel.
\newblock Responsive safety in reinforcement learning by {PID} {Lagrangian}
  methods.
\newblock In \emph{International Conference on Machine Learning (ICML)}, 2020.

\bibitem[Toussaint et~al.(1998)Toussaint, Michies, Faber, Commissaris, and van
  Die{\"e}n]{toussaint1998scaling}
HM~Toussaint, Yvonne~M Michies, Marije~N Faber, DAC~M Commissaris, and Jaap~H
  van Die{\"e}n.
\newblock Scaling anticipatory postural adjustments dependent on confidence of
  load estimation in a bi-manual whole-body lifting task.
\newblock \emph{Experimental brain research}, 120\penalty0 (1):\penalty0
  85--94, 1998.

\bibitem[{Unitree Robotics}()]{unitreeG1Spec}
{Unitree Robotics}.
\newblock {G1} humanoid robot: Specifications.
\newblock \url{https://www.unitree.com/g1}.
\newblock Accessed October 8, 2026.

\bibitem[Wang et~al.(2026{\natexlab{a}})Wang, Li, Chen, Truong, Xu, Abbeel,
  Duan, Sreenath, Kanazawa, Sferrazza, Shi, and Liu]{wang2026vlk}
Yen-Jen Wang, Jiaman Li, Sirui Chen, Takara~E. Truong, Pei Xu, Pieter Abbeel,
  Rocky Duan, Koushil Sreenath, Angjoo Kanazawa, Carmelo Sferrazza, Guanya Shi,
  and C.~Karen Liu.
\newblock {VLK}: Learning humanoid loco-manipulation from synthetic
  interactions in reconstructed scenes.
\newblock \emph{arXiv preprint arXiv:2606.30645}, 2026{\natexlab{a}}.

\bibitem[Wang et~al.(2026{\natexlab{b}})Wang, Wu, Abbeel, Duan, Malik,
  Sferrazza, Liu, Shi, and Kanazawa]{wang2026prism}
Zihan Wang, Zhen Wu, Pieter Abbeel, Rocky Duan, Jitendra Malik, Carmelo
  Sferrazza, C.~Karen Liu, Guanya Shi, and Angjoo Kanazawa.
\newblock Counterfactual video generation enables scalable humanoid
  loco-manipulation.
\newblock \emph{arXiv preprint arXiv:2609.38172}, 2026{\natexlab{b}}.

\bibitem[Xie et~al.(2026{\natexlab{a}})Xie, Zhang, Park, Wang, Wen, Li, Li,
  Ben, Weng, Ye, Minor, Wang, Jiang, Fidler, Kautz, Fan, Zhu, Luo, Iqbal, and
  Yuan]{xie2026grail}
Tianyi Xie, Haotian Zhang, Jinhyung Park, Zi~Wang, Bowen Wen, Jiefeng Li,
  Xueting Li, Qingwei Ben, Haoyang Weng, Yufei Ye, David Minor, Tingwu Wang,
  Chenfanfu Jiang, Sanja Fidler, Jan Kautz, Linxi Fan, Yuke Zhu, Zhengyi Luo,
  Umar Iqbal, and Ye~Yuan.
\newblock {GRAIL}: Generating humanoid loco-manipulation from world models.
\newblock \emph{arXiv preprint arXiv:2606.05160}, 2026{\natexlab{a}}.

\bibitem[Xie et~al.(2026{\natexlab{b}})Xie, Wen, Chang, Rabeti, Li, Yuan,
  Pons-Moll, and Birchfield]{xie2026cari4d}
Xianghui Xie, Bowen Wen, Yan Chang, Hesam Rabeti, Jiefeng Li, Ye~Yuan, Gerard
  Pons-Moll, and Stan Birchfield.
\newblock {CARI4D}: Category agnostic {4D} reconstruction of human-object
  interaction.
\newblock In \emph{Proceedings of the IEEE/CVF Conference on Computer Vision
  and Pattern Recognition}, 2026{\natexlab{b}}.

\bibitem[Yang et~al.(2025)Yang, Huang, Wu, Kanazawa, Abbeel, Sferrazza, Liu,
  Duan, and Shi]{yang2025omniretarget}
Lujie Yang, Xiaoyu Huang, Zhen Wu, Angjoo Kanazawa, Pieter Abbeel, Carmelo
  Sferrazza, C.~Karen Liu, Rocky Duan, and Guanya Shi.
\newblock {OmniRetarget}: Interaction-preserving data generation for humanoid
  whole-body loco-manipulation and scene interaction.
\newblock \emph{arXiv preprint arXiv:2509.26633}, 2025.

\bibitem[Zhao et~al.(2025)Zhao, Ze, Wang, Liu, Abbeel, Shi, and
  Duan]{zhao2025resmimic}
Siheng Zhao, Yanjie Ze, Yue Wang, C.~Karen Liu, Pieter Abbeel, Guanya Shi, and
  Rocky Duan.
\newblock {ResMimic}: From general motion tracking to humanoid whole-body
  loco-manipulation via residual learning.
\newblock \emph{arXiv preprint arXiv:2510.05070}, 2025.

\end{thebibliography}
\end{document}